\documentclass{article}

\usepackage[preprint,nonatbib]{tackling_climate_workshop_style}

\usepackage[utf8]{inputenc}
\usepackage[T1]{fontenc}
\usepackage{hyperref}
\usepackage{url}
\usepackage{booktabs}
\usepackage{amsfonts}
\usepackage{float}
\usepackage{amsmath}
\usepackage{graphicx}
\usepackage{nicefrac}
\usepackage{microtype}
\usepackage[numbers,sort&compress]{natbib}

\title{PIKA: A Physics-Informed Koopman Autoencoder for Glacier Mass Balance Forecasting}

\author{%
  Hardik Iyer\thanks{Corresponding authors. \quad \textsuperscript{\textdagger}Equal contributions.}\textsuperscript{*},
  Hetansh Waghela\textsuperscript{\textdagger} \textsuperscript{*},
  Akshat Bhalani\textsuperscript{\textdagger} \textsuperscript{*}\\
  SVKM's Dwarkadas J. Sanghvi College of Engineering\\
  Mumbai, India
  \And
  Ying-Jung Chen\textsuperscript{*}\\
  Georgia Institute of Technology\\
  Atlanta, GA, USA
}

\begin{document}

\maketitle

\begin{abstract}
Anthropogenic warming is driving sustained glacier mass loss worldwide, threatening seasonal meltwater supplies and contributing to sea-level rise. Yet multi-year glacier mass-balance forecasting remains difficult because in situ observations are sparse and geographically biased. We present PIKA, a compact Physics-Informed Koopman Autoencoder that predicts five years of annual glacier mass balance from historical observations, climate variables, and glacier attributes, without satellite imagery. Across a global benchmark of 121 glaciers, PIKA achieves performance comparable to a standard LSTM while using roughly one-ninth as many parameters. It also provides conformally calibrated prediction intervals and exposes a bounded latent memory with an interpretable timescale of about 3.5 years. Seed-paired ablations do not resolve an IID accuracy advantage for any individual component. Instead, we suggest that the model's compact, structured design provides stability and interpretability without requiring a large recurrent network, while sparse in situ observations remain the main limitation on multi-year forecasting.
These findings show that lightweight models trained on standard observational and climate data can provide transparent forecasts with calibrated uncertainty, offering a practical foundation for long-term water and energy planning as observational records expand.
\end{abstract}

\section{Introduction}

Glaciers regulate freshwater delivery to hundreds of millions of downstream
users, and their accelerating mass loss under anthropogenic warming
threatens irrigation, hydropower, and municipal water security while
measurably contributing to global sea-level rise
\citep{immerzeel2020,hugonnet2021,zemp2019}. Robust multi-year mass balance
forecasts are thus essential for water resource and hazard mitigation planning, yet
in-situ WGMS records remain sparse and geographically biased toward
European glaciers \citep{wgms2026,zemp2019}, mirroring data scarcity
limitations in mountain hydrological forecasting more broadly
\citep{gauch2019streamflow}.Remote sensing estimators are computationally expensive and degrade under cloud cover or debris \citep{maslov2025globally,diaconu2025dl4gam,putra2025jayawijaya}. Meanwhile, tabular climate-driven models are largely restricted to single-year reconstruction and gap-filling rather than forward projection \citep{bolibar2022,vandermeer2025minimal}. Consequently, current literature lacks a lightweight method for sustained, multi-year forecasting. Here we introduce PIKA, an imagery-free, lightweight tabular framework for five-year glacier mass-balance forecasting. By integrating WGMS records, static RGI attributes, and ERA5-Land reanalysis, PIKA models glacier decay via a contractive latent representation under prescribed climate forcing, outputting point predictions equipped with post-hoc calibrated quantile intervals. This work contributes: (i) a parameter-efficient architecture ($5.8\text{k}$ parameters) matching a $9\times$ larger LSTM baseline while preserving domain interpretability via learned climate response timescales; (ii) a rigorous three-tier evaluation assessing generalization across unseen glaciers and regional transfer under multi-seed statistical testing; and  (iii) glacier-level conformal uncertainty quantification delivering calibrated multi-year prediction bounds to assess climate impact and adaptation strategies.

\section{Data and methods}
\label{sec:method}

\subsection{Data}
\label{sec:data}

Mass balance comes from the World Glacier Monitoring Service glaciological
annual record \citep{wgms2026}. We join each glacier to RGI~6.0 for region,
median elevation, area, slope, and aspect \citep{rgi60}, rewriting a 5.0
identifier as \texttt{RGI60-} when the 6.0 field is empty. Over each survey
window we store positive-degree-day sum (PDD; daily-mean temperature above
$0^\circ$C), precipitation on days with daily-mean temperature $\le 1^\circ$C,
and mean summer temperature (JJA north of the equator, DJF south of it).
Missing WGMS begin/end dates become a hydrological year
(October--September in the north, April--March in the south) and we mark the
row estimated. The frozen original cohort uses ERA5-Land through Google Earth
Engine \citep{munozsabater2021era5land}. Expansion rows, and four glaciers we
later assigned to holdout, come from Open-Meteo
\citep{zippenfenig2023openmeteo}: ERA5-Land temperature at $\sim$9~km and ERA5
precipitation at $\sim$31~km \citep{hersbach2020era5}. Both cohorts use the same
temperature threshold. We leave a model-level rain/snow partition out of the
inputs. The network omits glacier identifiers and RGI region codes.

\begin{figure}[H]
  \centering
  \includegraphics[width=0.80\linewidth]{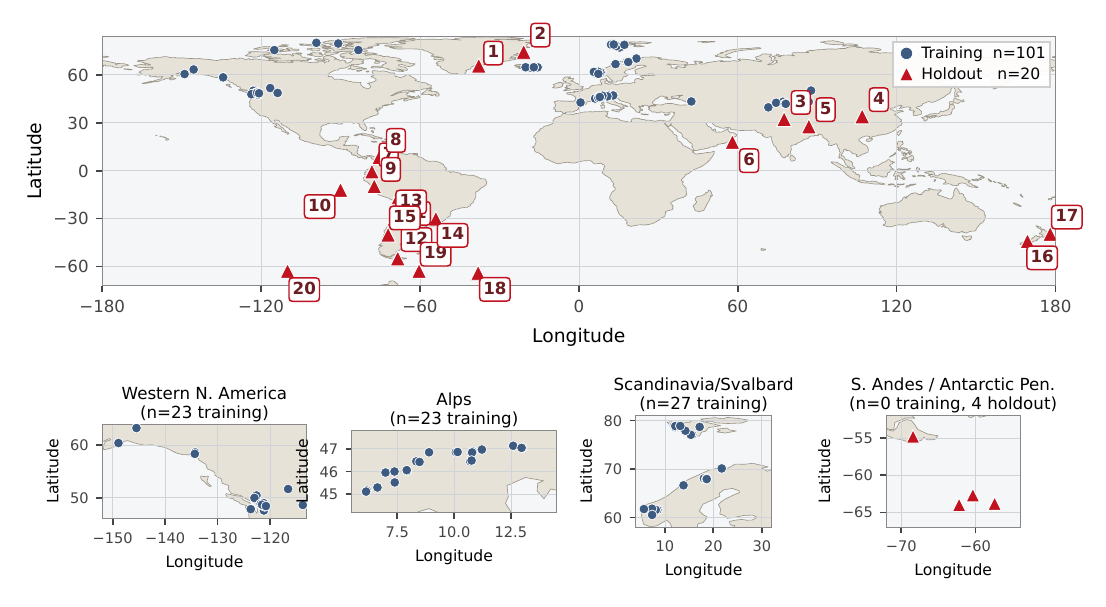}
  \caption{Glaciers in the expanded protocol. Blue circles: training
    population ($n=101$). Red triangles: 20 glaciers assigned to external
    holdout, numbered in the key. Close pairs are shifted on the world map
    so markers do not fuse. The southern inset is near true scale (Hurd is
    offset $1.8^\circ$ from Johnsons). Insets unstack western North America,
    the Alps, and Scandinavia/Svalbard. Training omits Himalayan and
    Antarctic glaciers. Evaluation tables use 15 of the 20 holdouts: five
    lack a valid strict 2019+ test window.}
  \label{fig:glacier-map}
\end{figure}

The panel has 5{,}033 annual rows (1946--2025) on 121 glaciers in 17
first-order RGI regions (Figure~\ref{fig:glacier-map}). We assign 101 glaciers
to the training population and hold out 20. Training excludes Greenland
(RGI~5), the Himalaya (14--15), New Zealand (18), and the Antarctic (19). Zongo
and Echaurren Norte remain the original trainers in RGI~16 and 17. We drop
Dokriani, send Johnsons, Hurd, Mera, and Pokalde to holdout, and drop training
glaciers with null RGI geometry. Training uses years $\le 2018$ and 2{,}259
windows of five history years plus five forecast years, complete in balance and
climate, with at most two estimated survey years. The IID test is the last
window with zero estimated years and forecast years in 2019 or later: 65
glaciers. Fifteen of the 20 holdouts have that window. LORO withholds whole
training regions; ten folds have enough data. LORO test windows start in 2014,
and we train those folds with fewer epochs.Detailed data in Appendix~\ref{app:footnotes}

\subsection{Method}
\label{sec:model}
\vspace{-0.6em}
PIKA is a residual latent-state model. The headline run uses latent
dimension 16 and hidden width 32 (5{,}852 parameters). We train a 48/96 copy
(35{,}068 parameters) with the same recipe as a capacity control. We take five
years of observed balance and climate and predict the next five. Water and
hydropower agencies plan storage and release on that horizon, and most WGMS
series still yield overlapping ten-year windows after we cut training at 2018.

\begin{figure}[ht]
    \centering
    \includegraphics[width=0.85\textwidth]{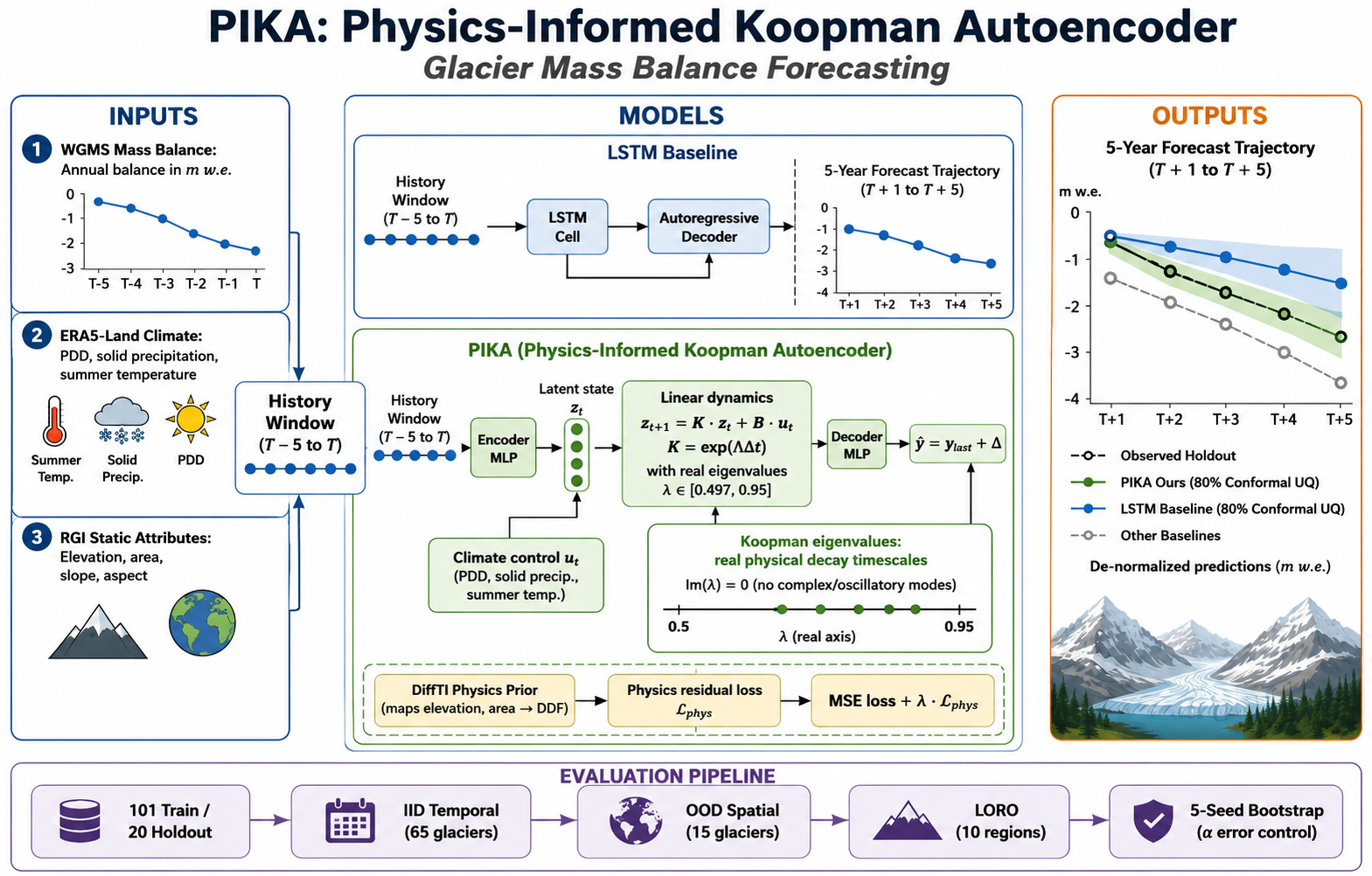}
    \caption{PIKA architecture: a residual latent-state model for five-year
      glacier mass-balance forecasting, compared against an LSTM baseline.}
    \label{fig:0f926659-eb46-46f2-9a7f-d93e81368504.png}
\end{figure}

An MLP encoder maps the five-year history of balance and climate to a latent
state $z_0$. At each forecast year we apply a linear map $K$, add a two-layer
GELU network of that year's prescribed climate, and decode a residual that we
add to the last observed balance. A linear climate skip, initialised at zero,
is bounded by $\tanh$. Persistence is the zero-residual prediction.
Appendix~\ref{app:equations} writes the update.
Figure~\ref{fig:0f926659-eb46-46f2-9a7f-d93e81368504.png} shows the layout.

Glacier response to climate is dissipative, so the latent step
$z_{k+1}=Kz_k+g_\phi(c_{t+k+1})$ is made contractive by construction. $K$ is the
matrix exponential of a symmetric generator $A=V\,\mathrm{diag}(\lambda)V^\top$
\citep{brunton2022koopman} with orthogonal $V$ and a one-year step; a sigmoid
holds each real, negative generator eigenvalue in $[-0.7,\,\log 0.95]$ so that
$K$'s eigenvalues lie in $[0.50,\,0.95]$, making the latent step contractive.
$K$ has no complex-conjugate pairs, so its decay rates read directly as
e-folding timescales $\tau_i = -1/\lambda_i$, i.e.\ climate-memory timescales;
$K$ sets how long a signal is retained, while climate enters the forecast
through the control network and decoder. A differentiable
temperature-index head \citep{hock2003temperature}, which models melt as
proportional to PDD and accumulation to solid precipitation, runs during
training. It maps elevation and area to two positive (z-scored) coefficients
$(\mathrm{DDF},\alpha)$, forming a melt-minus-accumulation term on z-scored climate,
\begin{equation}
  \widehat{\Delta b}^{\mathrm{TI}} = -\mathrm{DDF}\cdot\widetilde{\mathrm{PDD}} + \alpha\cdot\widetilde{\mathrm{precip}},
\end{equation}
and penalizing disagreement with the model's z-scored residual (weight $0.02$,
warmed over the first 10\% of epochs). The coefficients are not physical
degree-day factors. We omit this head from the forecast itself, as
geometry enters only through the training penalty,an earlier variant that
retained the head at inference transferred Alpine coefficients to
Himalayan glaciers and failed, so geometry acts as a regulariser, not a predictor.

The reported point forecast uses an MSE head, matching the LSTM objective,
alongside a monotone quantile head (levels $0.10,0.25,0.50,0.75,0.90$)
taking pinball loss at weight $0.3$ on the residual. Horizons are weighted
by $0.95^{k}$; training uses AdamW (learning rate $10^{-3}$, weight decay
$10^{-4}$), cosine decay, gradient clipping at 1, and 1{,}200 full-batch
epochs on z-scored (training-sequence) inputs. A ReLU term (weight $0.01$)
would raise $K$'s spectral radius above $0.5$, but the sigmoid already pins
eigenvalues to $[0.497,\,0.95]$, so that term contributes nothing.

Baselines: For comparative evaluation, we implemented: a two-layer autoregressive LSTM ($51{,}265$ parameters, hidden dimension 64) unrolled across multi-year horizons alongside prescribed climate forcings; site-specific temperature-index regressions calibrated on 88 sufficiently observed glaciers (reverting to persistence baselines otherwise); and tree-based ensembles (Random Forests and Gradient-Boosted Trees) operating on flattened historical and future climate features
\section{Results}
\label{sec:results}

We evaluate three tiers of increasing difficulty. The in-distribution (IID)
temporal test forecasts 2019 onward for 65 training glaciers. The
out-of-distribution (OOD) spatial holdout forecasts 15 glaciers in regions
with few or no training glaciers. Leave-one-region-out (LORO) transfer
withholds each of 10 first-order RGI regions in turn. Errors are root-mean-square
error (RMSE) in metres of water equivalent (m~w.e.), pooled over glacier-years,
and weighted mean absolute percentage error (WMAPE, Eq.~\ref{eq:wmape}), which
is the mean absolute error as a fraction of the mean observed balance. Every
tier drives the models with reanalysis climate for the forecast years, so the
scores measure skill when future forcing is known. An operational forecast
driven by seasonal predictions or climate projections would add forcing error
to these numbers. Neural IID scores are five-seed means; OOD and LORO
use a single seed and should be read as indicative. To isolate the Koopman
operator, we also train a residual MLP: PIKA with $K$ removed, decoding each
forecast year independently from $z_0$ plus that year's climate control, under
the same recipe (5{,}580 parameters).

\begin{table}[ht]
\centering
\caption{Pooled RMSE (m~w.e.) and OOD WMAPE. IID: 65 glaciers, last strict
2019+ window. OOD: 15 holdout glaciers. LORO: mean over 10 regions. Neural IID
entries are five-seed mean $\pm$ sd; neural OOD and LORO entries are seed~0.
$\dagger$: single deterministic fit. Residual MLP: PIKA with the operator $K$
removed. Dashes: not run. Bold: lowest in column; no IID difference between
neural models is statistically resolved. Detailed figures in
Appendix~\ref{app:figures}.}
\label{tab:main_results}
\setlength{\tabcolsep}{4pt}
\begin{tabular}{lrcccc}
\toprule
\textbf{Model} & \textbf{Params} & \textbf{IID RMSE} & \textbf{OOD RMSE}
    & \textbf{OOD WMAPE} & \textbf{LORO RMSE} \\
\midrule
PIKA (16/32)       & 5.9k  & $0.845 \pm 0.046$          & 0.901          & 69.5\%          & 0.80 \\
PIKA (48/96)       & 35.1k & $0.837 \pm 0.030$          & \textbf{0.769} & \textbf{55.3\%} & --   \\
Residual MLP       & 5.6k  & $\mathbf{0.806 \pm 0.045}$ & 0.784          & 59.6\%          & --   \\
LSTM               & 51.3k & $0.822 \pm 0.033$          & 0.933          & 62.0\%          & \textbf{0.61} \\
XGBoost            & --    & $0.882^{\dagger}$          & 0.941          & 65.0\%          & --   \\
Random Forest      & --    & $1.008^{\dagger}$          & 1.184          & 79.1\%          & --   \\
PDD/TI             & --    & $0.855^{\dagger}$          & 0.949          & 71.9\%          & --   \\
Naive persistence  & 0     & $1.403^{\dagger}$          & 0.949          & 71.9\%          & --   \\
\bottomrule
\end{tabular}
\end{table}

\textbf{In distribution, compact models match a larger LSTM, and a
per-glacier regression matches both.} PIKA (16/32) reaches
$0.845\pm0.046$~m~w.e.\ against $0.822\pm0.033$ for the LSTM, with
$9\times$ fewer parameters. PIKA does not outperform the LSTM: the LSTM has the
lower mean and wins four of five seeds, but the paired 95\% interval for the
difference, $[-0.085, +0.041]$, includes zero. All learned models improve
substantially on persistence ($1.403$). The temperature-index regression
(PDD/TI), fitted separately to each glacier, scores $0.855$, within the same
range. Where a glacier has its own record, a site-specific linear model
remains a strong reference, and none of the shared models clearly improves
on it.

\textbf{The structural components shape interpretability, not accuracy.}
To isolate each component, we retrained every variant on the same five seeds
and scored it as a paired difference against the full model
(Table~\ref{tab:ablation}). Removing the temperature-index regularizer, the
quantile loss, or residual anchoring, or enlarging the model to 48/96, leaves
IID RMSE unchanged within seed noise. Removing the Koopman operator altogether
gives the residual MLP, which is slightly lower on average (paired difference
$-0.038$, 95\% interval $[-0.115, +0.020]$). We therefore do not attribute
PIKA's accuracy to its physics-informed or Koopman components. What the
operator adds is a readable, bounded latent memory. Its eigenvalues are real
and contractive by construction, so a forecast cannot diverge as it is rolled
forward, and the leading eigenvalue (spectral radius $0.755$, seed~0)
corresponds to an e-folding timescale of about 3.5~years. Neither the LSTM
nor the MLP exposes an equivalent quantity.

\textbf{Transfer to unseen regions is unresolved.} On the 15 OOD glaciers,
PIKA (48/96) has the lowest RMSE ($0.769$) and WMAPE ($55.3\%$). PIKA (16/32)
has lower RMSE than the LSTM ($0.901$ vs.\ $0.933$) but higher WMAPE
($69.5\%$ vs.\ $62.0\%$). The ranking therefore depends on the metric, because
RMSE rewards avoiding a few large errors while WMAPE weights all errors
equally. These OOD numbers come from one seed, and they move a lot between
seeds: the residual MLP's OOD RMSE ranges from $0.739$ to $0.970$ across its
five seeds, more than the gap between any two neural models. Under LORO the
LSTM is lower in nine of ten regions ($0.61$ vs.\ $0.80$; region-resampled
95\% interval for the difference $[-0.318, -0.078]$). The gap is concentrated:
Alaska and western Canada/US account for over half of it, the two models are
within $0.04$~m~w.e.\ in the Alps and the Caucasus, and PIKA is lower in
Central Asia. PIKA also falls below persistence in Alaska, Arctic Canada
North, and Svalbard, while the LSTM does so only in Svalbard. The OOD and LORO
tiers both test transfer to unseen regions, yet they rank PIKA and the LSTM in
opposite order. Because they also differ in training budget and test period
(LORO trains for fewer epochs and tests from 2014 onward), we read neither as
evidence that one model transfers better. With no more than 24 monitored
glaciers per region, the record itself limits what regional generalisation
can be measured.

\textbf{Calibrated intervals are wide.} Raw 80\% quantile intervals cover
only 59.2\% of held-out IID points (mean width 1.28~m~w.e.). Glacier-split
conformal calibration (39 calibration and 26 evaluation glaciers) restores
coverage to 83.8\% at a mean width of 2.45~m~w.e., about $1.6\times$ the mean
absolute annual balance of the test set. These intervals are honest about how
uncertain a five-year forecast from the current record is.

\section{Limitations}
\label{sec:limitations}

The main limitation of this work is data sparsity: our panel holds 5{,}033 annual records on 121 glaciers, concentrated in the Alps, Scandinavia, and western North America, with no training glaciers in the Himalaya, Antarctic, New Zealand, or Greenland. Requiring ten contiguous years leaves only 65 IID test glaciers and 15 OOD holdouts, so statistical power is low. All paired ablation intervals span zero, OOD and LORO (single-seed) rank PIKA and the LSTM in opposite order, and the 3.5-year memory timescale comes from one seed, so we claim stability and interpretability rather than an accuracy gain. PIKA is also imagery-free by design, so it cannot use visual information on snow cover, debris, or terminus change, and such data are themselves sparse in time, degraded by cloud and debris, and rarely paired with in situ mass balance labels. Coarse ERA5-Land/Open-Meteo forcing ($\sim$9--31~km), estimated survey dates, and the assumption of known future climate further limit operational use, and conformal intervals reach 83.8\% coverage only by widening to 2.45~m~w.e. Denser in situ coverage, supplemented by geodetic and remote-sensing products, is needed to compare architectures reliably.

\section{Conclusion}
\label{others}

Benchmarking across 121 glaciers shows that PIKA matches a $9\times$ larger LSTM baseline in distribution using only 5,852 parameters. By constraining stability directly, the model uncovers physically meaningful latent decay timescales that standard recurrent models miss, showing that inductive structure can compensate for model size. Data availability remains a bottleneck: coarse
ERA5-Land forcing, regional WGMS imbalances, and short records constrain
leave-one-region-out transfer and restrict evaluation to post-2019
holdouts. Future work should pursue higher-resolution downscaled climate
inputs, graph structured topological encoders, and few-shot meta-learning
for the under sampled tropical and polar regimes most consequential for
sea-level projections. As a direct signal of climate forcing governing sea level rise and downstream freshwater availability, glacier mass balance makes such forecasting directly relevant to climate model evaluation and adaptation planning.

\bibliographystyle{unsrtnat}
\bibliography{references}

\appendix
\section{Appendix}
\subsection{Data Source and Code}
\label{app:footnotes}

\begin{itemize}
  \item WGMS database versions: \url{https://wgms.ch/data_databaseversions/}
  \item RGI 6.0: \url{https://nsidc.org/data/nsidc-0770/versions/6}
  \item ERA5-Land (Google Earth Engine): \url{https://developers.google.com/earth-engine/datasets/catalog/ECMWF_ERA5_LAND_HOURLY}
  \item ERA5 single levels (Copernicus CDS): \url{https://cds.climate.copernicus.eu/datasets/reanalysis-era5-single-levels?tab=overview}
  \item Open-Meteo historical weather API: \url{https://open-meteo.com/en/docs/historical-weather-api}
  \item Code repository: \url{https://github.com/anonymous-research-submission-1/PIKA}
\end{itemize}

\subsection{Equations}
\label{app:equations}

Notation: $H=5$ history years, $F=5$ forecast years, climate dimension $C=3$,
latent width $d=16$ (headline) or $48$ (capacity control). All network
arithmetic is in z-scored coordinates; we write a tilde for that space and
drop it when the meaning is clear. The one-year step is $\Delta t=1$.

\subsubsection{Climate covariates}
For a survey window of daily-mean temperature $T_d$ ($^\circ$C) and
precipitation $P_d$,
\begin{align}
  \mathrm{PDD}
  &= \sum_{d:\,T_d>0} T_d,
  \label{eq:pdd}\\
  \mathrm{solid\ precip}
  &= \sum_{d:\,T_d\le 1} P_d,
  \label{eq:solid}\\
  T_{\mathrm{summer}}
  &= \operatorname{mean}\{T_d: d\in\mathrm{JJA}\}
    \quad\text{(DJF south of the equator).}
  \label{eq:summer}
\end{align}
The climate vector is
$c=({\mathrm{PDD}},\,\mathrm{solid\ precip},\,T_{\mathrm{summer}})$.
Missing WGMS begin/end dates become a hydrological year
(October--September north, April--March south). Inputs to the network are
z-scored from the training sequences,
$\tilde{x}=(x-\mu)/\sigma$.

\subsubsection{Residual latent update}
An MLP encoder maps the concatenated history
$(b_{t-H+1:t},\,c_{t-H+1:t})$ to $z_0\in\mathbb{R}^{d}$. For forecast step
$k=0,\ldots,F-1$,
\begin{align}
  z_{k+1}
  &= K z_k + g_{\phi}(c_{t+k+1}),
  \label{eq:latent}\\
  \widehat{\Delta b}_{t+k}
  &= d_{\psi}(z_{k+1}) + \tanh(w^{\top} c_{t+k+1}),
  \label{eq:decode}\\
  \hat{b}_{t+k}
  &= b_{t} + \widehat{\Delta b}_{t+k}.
  \label{eq:residual}
\end{align}
$g_{\phi}$ is a two-layer GELU climate-control network and $d_{\psi}$ is a
two-layer point decoder. The skip $w$ is a linear map, initialised at zero.
The decoder target is $\Delta b_{t+k+1}=b_{t+k+1}-b_t$ in normalised units;
\eqref{eq:residual} rebuilds the absolute series. Persistence is the
zero-residual prediction $\widehat{\Delta b}=0$.

\subsubsection{Contractive Koopman operator}
$K$ is the matrix exponential of a symmetric generator
\citep{brunton2022koopman},
\begin{equation}
  K = \exp(A\,\Delta t),
  \qquad
  A = V \operatorname{diag}(\lambda) V^{\top},
  \label{eq:koopman}
\end{equation}
with $\Delta t=1$~year. $V$ is obtained by QR factorisation of a free matrix
(signs of the $R$ diagonal absorbed into $Q$ so $V$ is unique). Each
eigenvalue of $A$ is real and negative,
\begin{equation}
  \lambda_i
  = -0.7 + \bigl(\log 0.95 + 0.7\bigr)\,\sigma(\theta_i)
  \in [-0.7,\,\log 0.95],
  \label{eq:eigs}
\end{equation}
so the eigenvalues of $K$ lie in $[\mathrm{e}^{-0.7},\,0.95]\approx[0.497,\,0.95]$
by construction. There are no complex-conjugate pairs. E-folding timescales
are
\begin{equation}
  \tau_i = -1/\lambda_i
  \qquad\text{(equivalently }\tau_i=-1/\log\mu_i\text{ for }\mu_i=\mathrm{e}^{\lambda_i}\text{)}.
  \label{eq:tau}
\end{equation}

\subsubsection{Monotone quantile head}
An auxiliary head predicts quantiles
$\tau\in\{0.10,0.25,0.50,0.75,0.90\}$ of the residual. Softplus gaps around
the median enforce $q_{0.10}\le\cdots\le q_{0.90}$. Quantiles are then
recentered on the MSE point,
\begin{equation}
  q \leftarrow q - q_{0.50} + \widehat{\Delta b},
  \label{eq:qcenter}
\end{equation}
so reported RMSE uses the MSE head, not the pinball median. Pinball loss at
level $\tau$ is
\begin{equation}
  \ell_{\tau}(e)
  = \max\bigl(\tau e,\,(\tau-1)e\bigr),
  \qquad
  e = \Delta b - \hat{q}_{\tau}.
  \label{eq:pinball}
\end{equation}

\subsubsection{Temperature-index regularizer (training only)}
A two-layer GELU map sends z-scored (elevation, area) to two positive
coefficients $(\mathrm{DDF},\alpha)=\mathrm{softplus}(\cdot)$. On z-scored
climate,
\begin{equation}
  \widehat{\Delta b}^{\mathrm{TI}}
  = -\mathrm{DDF}\cdot\widetilde{\mathrm{PDD}}
    + \alpha\cdot\widetilde{\mathrm{precip}}.
  \label{eq:ti}
\end{equation}
The coefficients are in z-scored units, not physical degree-day units. The
head is omitted from $\hat{b}$. The penalty is
\begin{equation}
  \mathcal{L}_{\mathrm{TI}}
  = \omega(e)\,
    \bigl\|\widehat{\Delta b}-\widehat{\Delta b}^{\mathrm{TI}}\bigr\|_{2}^{2},
  \qquad
  \omega(e)=\min\bigl(1,\,e/(0.1\,E)\bigr),
  \label{eq:ti-loss}
\end{equation}
with weight $0.02$ and warmup over the first 10\% of $E=1200$ epochs.

\subsubsection{Spectral-floor term}
\begin{equation}
  \mathcal{L}_{\rho}
  = \operatorname{ReLU}\bigl(0.5 - \rho(K)\bigr),
  \qquad
  \rho(K)=\max_i|\mathrm{e}^{\lambda_i}|.
  \label{eq:lyap}
\end{equation}
The sigmoid in \eqref{eq:eigs} already pins $\rho(K)\ge 0.497$, so
$\mathcal{L}_{\rho}\equiv 0$ and contributes no gradient.

\subsubsection{Training objective}
Horizon weights $\gamma_k=0.95^{k}$. With pinball weight $0.3$, TI weight
$0.02$, and spectral-floor weight $0.01$,
\begin{equation}
  \mathcal{L}
  = \frac{1}{NF}\sum_{n,k}
      \gamma_k\bigl(\widehat{\Delta b}{n,k}-\Delta b{n,k}\bigr)^{2}
    + 0.3\,\mathcal{L}_{\mathrm{pinball}}
    + 0.02\,\mathcal{L}_{\mathrm{TI}}
    + 0.01\,\mathcal{L}_{\rho}.
  \label{eq:loss}
\end{equation}
AdamW ($10^{-3}$, weight decay $10^{-4}$), cosine decay, gradient clip at
$1$, $1200$ full-batch epochs.

The LSTM baseline is trained for $900$ epochs on absolute (not residual)
normalised balance with teacher-forced history and autoregressive unrolling
on its own predictions, receiving the same prescribed future climate.
Per-glacier temperature-index regressions fit
$b\sim({\mathrm{PDD}},\,\mathrm{solid\ precip})$ on glaciers with at least
five training years; a glacier without a fit uses persistence.

\subsubsection{Metrics}
Pooled RMSE over all glacier--horizon pairs $\mathcal{I}$,
\begin{equation}
  \mathrm{RMSE}
  = \sqrt{\frac{1}{|\mathcal{I}|}\sum_{(g,k)\in\mathcal{I}}
      \bigl(b_{g,k}-\hat{b}_{g,k}\bigr)^{2}}.
  \label{eq:rmse}
\end{equation}
Region-balanced RMSE (notebook): mean of per-glacier RMSEs within each RGI
region, then the unweighted mean across regions. Weighted MAPE,
\begin{equation}
  \mathrm{WMAPE}
  = \frac{\sum |b-\hat{b}|}{\sum |b|}.
  \label{eq:wmape}
\end{equation}
The five-seed interval for $(\mathrm{RMSE}{\mathrm{LSTM}}-\mathrm{RMSE}{\mathrm{PIKA}})$
is a percentile bootstrap of the five paired seed means ($5000$ resamples),
not a glacier-cluster interval.

\subsubsection{Split conformal intervals}
Raw $80\%$ intervals are $[q_{0.10},\,q_{0.90}]$. On a glacier split
($n_{\mathrm{cal}}$ calibration glaciers), the nonconformity score at
horizon $h$ is
\begin{equation}
  s_{g,h}
  = \max\bigl(q_{0.10}(g,h)-b_{g,h},\;
              b_{g,h}-q_{0.90}(g,h)\bigr).
  \label{eq:score}
\end{equation}
With $n=|\text{calibration scores}|$ (five horizons pooled per glacier) and
$\alpha=0.20$,
\begin{equation}
  \hat{q}
  = \operatorname{Quantile}{(1-\alpha)(1+1/n)}(\{s{g,h}\}),
  \label{eq:qhat}
\end{equation}
and the inflated interval is
$[q_{0.10}-\hat{q},\,q_{0.90}+\hat{q}]$. Coverage is the fraction of
held-out glacier--horizon points that fall inside..
\subsection{Ablation Study}
\label{app:ablation}
To isolate the contribution of individual architectural components, we retrain
all ablation variants across five independent seeds and compute within-seed
paired differences $\Delta = \text{RMSE}_{\text{variant}} -
\text{RMSE}_{\text{full}}$, such that positive values favour the full PIKA
configuration. Table~\ref{tab:ablation} reports the mean, standard deviation,
and 95\% bootstrap confidence intervals across seeds. All confidence intervals
span zero, indicating that no single component produces a statistically
distinguishable effect on IID temporal accuracy. Notably, the Lyapunov
regularisation term is completely inert ($\Delta = 0.000$ m w.e.), an
algebraic consequence of the sigmoid-bounded generator parameterisation, which
constrains the transition eigenvalues within $[0.497, 0.95]$ and renders the
ReLU-based Lyapunov loss identically zero throughout training. Removal of
residual (delta) learning yields the largest mean shift ($+0.037$ m w.e.), but
its interval spans zero and its cross-seed standard deviation ($0.058$) exceeds
the effect, with the sign reversing on one seed. We therefore report the
component effects as jointly unresolved rather than ranking them.
\begin{table}[ht]
\centering
\caption{Five-seed paired ablation study
($\Delta = \text{RMSE}_{\text{variant}} - \text{RMSE}_{\text{full}}$).
Positive values favour the full PIKA model.}
\label{tab:ablation}
\setlength{\tabcolsep}{8pt}
\begin{tabular}{lccc}
\hline
\textbf{Component Removed} & \textbf{Mean $\Delta$ RMSE} &
\textbf{SD($\Delta$)} & \textbf{95\% CI} \\ \hline
No physics prior      & $-0.0054$ & $0.0148$ & $[-0.0180,\;+0.0050]$ \\
No Lyapunov reg.      & $+0.0000$ & $0.0000$ & $[+0.0000,\;+0.0000]$ \\
No quantile loss      & $-0.0007$ & $0.0427$ & $[-0.0354,\;+0.0292]$ \\
PIKA large (48/96) & $-0.0075$ & $0.0355$ & $[-0.0354,\;+0.0196]$ \\
No residual learning  & $+0.0370$ & $0.0582$ & $[-0.0156,\;+0.0736]$ \\ \hline
\end{tabular}
\end{table}
\subsection{Uncertainty Quantification and Conformal Calibration}
\label{app:uq}
Raw prediction intervals produced by the quantile decoder are systematically
under-dispersed due to the cross-glacier generalisation gap: the raw 80\%
nominal intervals achieve only 59.2\% empirical coverage (width 1.281 m w.e.)
on unseen test glaciers. To correct this, we apply glacier-level
split-conformal calibration using a disjoint calibration set of 39 independent
glaciers. The resulting non-conformity scores are used to inflate prediction
intervals for 26 held-out test glaciers. As shown in
Table~\ref{tab:calibration}, conformal calibration recovers valid marginal
coverage of 83.8\% for the 80\% nominal target, with interval width increasing
to 2.447 m w.e. This calibration is post-hoc and distribution-free, requiring
no retraining of the base model.
\begin{table}[ht]
\centering
\caption{Prediction interval calibration: raw model quantiles vs.\
glacier-level split-conformal calibration (80\% nominal target).}
\label{tab:calibration}
\setlength{\tabcolsep}{10pt}
\begin{tabular}{ccc}
\hline
\textbf{Method} & \textbf{Empirical Coverage (\%)} &
\textbf{Interval Width (m w.e.)} \\ \hline
Raw Quantiles & 59.2\% & 1.281 \\
Conformal     & \textbf{83.8\%} & \textbf{2.447} \\ \hline
\end{tabular}
\end{table}

\newpage
\subsection{Result Figure}
\label{app:figures}

\begin{figure}[ht]
\centering
\includegraphics[width=\textwidth]{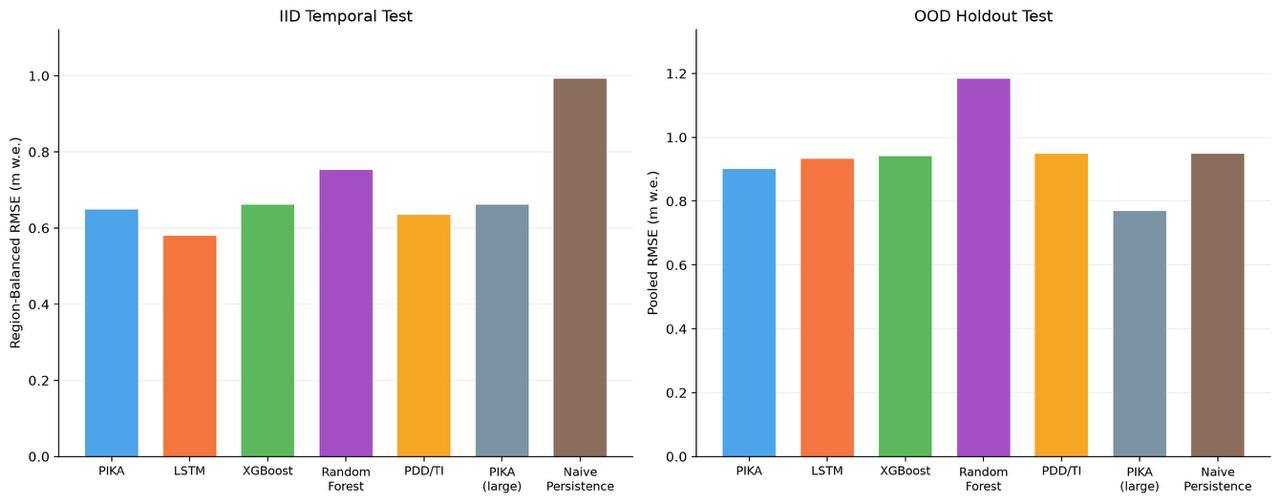}
\caption{Full model comparison across IID and OOD evaluation tiers (seed 0). 
\textit{Left:} Region-balanced RMSE on the 65-glacier IID temporal test, 
where the LSTM achieves the lowest single-seed error. \textit{Right:} Pooled 
RMSE on the 15-glacier OOD spatial holdout, where the larger PIKA v2 
(48/96) significantly outperforms all other baselines. Note that IID results 
for PIKA and LSTM are single-seed (seed 0) values shown here; the 
five-seed averaged results are reported in Table~1 }
\label{fig:model_comparison}
\end{figure}

% \begin{figure}[ht]
% \centering
% \includegraphics[width=\textwidth]{fig5_uncertainty_fan}
% \caption{Uncertainty quantification for representative IID (left, glacier 
% id\,=\,0) and OOD (right, glacier id\,=\,1538) test cases. Blue shaded 
% bands show raw 80\% and 50\% prediction intervals from the quantile head; 
% pink shaded band shows the post-hoc conformal 80\% prediction interval. 
% While conformal calibration successfully widens the safety margins, the OOD 
% glacier (right) illustrates a severe distribution shift: an extreme mass loss 
% event causes the observed trajectory to fall outside even the calibrated 80\% 
% conformal bounds in later years (h=4, 5). This highlights the limits of 
% post-hoc calibration under extreme spatial distribution shifts.}
% \label{fig:uncertainty_fan}
% \end{figure}

\end{document}